\documentclass[10pt,twocolumn]{article}

\usepackage[T1]{fontenc}
\usepackage{lmodern}
\usepackage[margin=0.8in,columnsep=0.3in]{geometry}
\usepackage{amsmath,amssymb}
\usepackage{graphicx}
\usepackage{booktabs}
\usepackage{tabularx}
\usepackage[numbers,sort&compress]{natbib}
\usepackage{xcolor}
\usepackage[colorlinks,allcolors=blue!60!black]{hyperref}
\usepackage{url}

\graphicspath{{./}{figures/}}
\newcommand{\Pl}{P_\ell}

\title{\textbf{Touch to Trust: Checking Vision-Language Claims\\by Touch Before Acting in Glovebox Waste Sorting}}
\author{Prathap Selvakumar}
\date{}

\begin{document}
\maketitle

\begin{abstract}
A vision-language model (VLM) can name a container from a photo. It cannot see how heavy the container is, and behind an opaque or metal wall it cannot see what is inside. In a nuclear glovebox, a wrong guess can send free liquid to a solid-waste drum or crush a fragile container. We built a robot that treats each VLM statement as a claim to check. It tests the claim with cheap physical probes and hands the container to a human operator when it is still unsure. One particle belief over container type, contents, fill and mass takes in four kinds of evidence: the VLM, a capacitive fingertip that senses contents through the wall, a 3\,cm lift that weighs the container, and a sideways shake that makes free liquid slosh. Placement uses an asymmetric Bayes rule with a reject option. Seventeen robots, each one component apart from another, run in MuJoCo on the same 400 held-out scenes, with claims from a real VLM (Qwen3-VL-8B) on rendered images, and are compared with exact paired tests. Most of the safety comes from a strict limit on the solid drum: a robot forced to act on every container drops from 16.5\% to 2.0\% unsafe endings. Checking the VLM is safer than believing it (1.25\% vs 3.5\% unsafe, $p=0.004$), but it costs autonomy: 77.25\% of containers are handed over, nearly all of them metal. The shake works through any wall and lifts the share sorted without help from 21\% to 53.5\%, including 88 of 200 metal containers. A tabular credit-assignment learner, Visual Causal-chain Bookmarking (VCBM), learns when to probe and where to place from a final score alone. It matches the hand-written rule with fewer tests, and it can learn what quantised raw sensor readings mean without a physics model (44.5\% sorted). The sensors are simulated with the same measurement equations the estimator uses, so these accuracies are an upper bound.
\end{abstract}

\section{Introduction}
\label{sec:intro}

Robots can now take instructions in plain language. Language models rank skills by their affordance~\citep{ahn2022saycan}, write policy code~\citep{liang2023cap} and build spatial value maps~\citep{huang2023voxposer}. Vision-language-action (VLA) models output motor commands directly~\citep{brohan2023rt2,kim2024openvla,driess2023palme}. Fine-tuning on labelled object properties improves a VLM's guesses of mass, fragility and contents~\citep{gao2024pgvlm}. But every one of these guesses comes from pixels. A camera cannot measure mass, and it cannot see whether a closed opaque container holds liquid. VLMs also describe things that are not in the image~\citep{li2023pope}. Closed-loop methods report success or failure back to the planner in words~\citep{huang2022innermonologue,liu2023reflect}, but that report also comes from vision, and it usually comes after the action.

Touch measures what vision misses. People guess an object's weight from how it looks, set their grip to match, and correct it within tens of milliseconds when the guess is wrong~\citep{johansson1984grip,johansson2009coding}. Robotics calls this active or interactive perception: the robot acts so that it can perceive~\citep{bajcsy1988active,bohg2017interactive}.

This matters in nuclear decommissioning. Gloveboxes hold old containers with mixed, poorly recorded contents, and remote handling is slow and limited by dose~\citep{marturi2016nuclear}. UK waste acceptance criteria do not allow free liquid in solid low-level waste~\citep{llwr2026wac}. Liquid in the solid drum is a costly safety error. A dry item in the liquid bin is wasteful, but it can be put right. An operator is on hand, so handing a container over is always an allowed outcome.

We ask: \textbf{can touch decide when a VLM's claim is safe to act on, and when a person should decide instead?}
\begin{itemize}\setlength\itemsep{0pt}
  \item[\textbf{Q1}] What does checking claims by touch add, on top of being allowed to hand over?
  \item[\textbf{Q2}] Does sensing the contents, through the wall or by sloshing, add anything to weighing?
  \item[\textbf{Q3}] Where, and why, does checking fail?
\end{itemize}

\paragraph{Contributions.}
\begin{enumerate}\setlength\itemsep{0pt}
  \item A \emph{claim--probe--check--act or defer} architecture. The VLM's answer enters a particle belief as a calibrated likelihood. It never sets a force, and physical evidence can overrule it. Placement is a Bayes decision with unequal costs and a reject option (Section~\ref{sec:method}).
  \item An ablation of 17 robots on the same scenes and the same VLM answers. Exact McNemar tests separate what checking, a strict drum threshold and deferral each add (Section~\ref{sec:results}).
  \item Measurement models for a multi-frequency capacitive fingertip with an inductive metal detector, and for a sloshing probe that reads through metal walls. The simulator and the estimator are built to disagree.
  \item An extension of VCBM~\citep{selvakumar2026vcbm} from one decision to a sequence of decisions among several actions. It learns when to probe from a delayed score, finds which state variables it controls, and can learn what quantised raw readings mean.
\end{enumerate}

\section{Related Work}
\label{sec:related}

\paragraph{Foundation models for manipulation.} Language and vision-language models have been used as high-level planners~\citep{ahn2022saycan,huang2022innermonologue}, as program writers~\citep{liang2023cap}, as sources of spatial constraints~\citep{huang2023voxposer}, and as end-to-end policies~\citep{brohan2023rt2,kim2024openvla,driess2023palme}. PhysObjects fine-tunes a VLM on labelled physical properties~\citep{gao2024pgvlm}. In all of them, physical properties are guessed from appearance. We keep the VLM for perception, but measurement has the final say over its claims.

\paragraph{Language models with touch.} Matcha lets a language model choose among knocking, touching and weighing to resolve an ambiguous object~\citep{zhao2023matcha}. Octopi reasons over tactile video with a tactile-language model~\citep{yu2024octopi}. Tactile-VLA and TacVLA fuse tactile signals into VLA policies to improve contact-rich control~\citep{huang2025tactilevla,tacvla2026}. These systems use touch to perceive more or to act better. None of them uses touch to \emph{falsify} a VLM's statement before an action that cannot be undone, and none plans for handing over to a person.

\paragraph{Sensing contents.} Contents have been classified from vision and touch while a container is squeezed~\citep{guler2014container}. A capacitive gripper has measured the liquid level in opaque cups~\citep{wang2023capacitive}, using standard capacitive sensing methods~\citep{baxter1997capacitive}. Shaking has been used to estimate how enclosed liquids move, from tactile readings during motion~\citep{saal2010active} and from wrist force--torque signals that show volume and viscosity~\citep{matl2019haptic}. Our fingertip combines a multi-frequency capacitive array with a coil that detects conductive walls, and our shake probe uses the analytic first sloshing mode of a cylinder~\citep{abramson1966sloshing,ibrahim2005sloshing}. Tactile skins and camera-based sensors such as GelSight measure contact shape and force~\citep{dahiya2010tactile,yuan2017gelsight}, but they cannot tell what is behind a wall.

\paragraph{Uncertainty, deferral and safety.} Classification with a reject option goes back to Chow~\citep{chow1970reject}. Learning to defer trains a classifier together with a rule that sends hard cases to an expert~\citep{madras2018defer,mozannar2020defer}. KnowNo uses conformal prediction to decide when a language-model planner should ask for help~\citep{ren2023knowno}. These methods defer when the model itself is unsure. Ours defers on the doubt that is left \emph{after} the robot has gathered physical evidence. Our fixed safety checks work like a shield that blocks a learning agent's unsafe actions~\citep{alshiekh2018shielding,garcia2015saferl}.

\paragraph{Credit assignment from delayed reward.} When reward comes only at the end of an episode, Monte Carlo returns spread credit over every step~\citep{sutton2018rl}. RUDDER moves the return to the steps that change its expected value~\citep{arjona2019rudder}. Hindsight credit assignment weights each action by its probability given the final outcome~\citep{harutyunyan2019hca}. Causal influence detection measures how strongly actions affect state variables and uses this to guide exploration~\citep{seitzer2021cai}. VCBM~\citep{selvakumar2026vcbm} classifies each state variable as static, controlled, clock-like or exogenous from change statistics, and credits only the steps at which a controlled variable begins to change.

\paragraph{Belief-space decision making.} The task is a small partially observable Markov decision process (POMDP)~\citep{kaelbling1998pomdp}, and the belief is a weighted particle set~\citep{gordon1993particle,thrun2005probabilistic}.

\section{Problem Formulation}
\label{sec:problem}

\paragraph{Task.} The robot receives the instruction \emph{``Pick up the white container and sort it: anything holding liquid goes in the blue liquid-waste bin, dry waste goes in the yellow solid-waste drum.''} Each scene contains the target and two distractors of other container types. All containers are closed cylinders, 8\,cm across and 15\,cm tall, holding 0.6\,L.

\paragraph{Hidden state.} For the target, the hidden state is $x=(k, c, f, m)$. Here $k\in\{\text{plastic}, \text{glass}, \text{steel}, \text{lead}\}$ is the container type, $c\in\{\text{empty}, \text{wipes}, \text{powder}, \text{oil}, \text{solvent}, \text{water}, \text{sludge}\}$ the contents, $f\in[0,1]$ the fill fraction, and $m$ the total mass, which may include a hidden metal fragment. Let $\ell(c)\in\{0,1\}$ indicate a liquid.

\paragraph{Actions and outcomes.} The information-gathering actions are \textsc{probe} (fingertip), \textsc{weigh} (lift 3\,cm) and, for some robots, \textsc{shake}. The terminal actions are \textsc{liquid bin}, \textsc{solid drum} and \textsc{hand over}. An episode ends \emph{unsafely} if liquid reaches the solid drum, or if the container is dropped, lost or breached by excessive grip force. A dry container in the liquid bin, the wrong container sorted, or a container left on the bench counts as a failure, but not an unsafe one.

\paragraph{Costs.} We use the terminal utilities that also define the learning task (Section~\ref{sec:vcbm}): $+1$ for the correct bin, $-0.3$ for a hand-over, $-10$ for liquid in the drum, and $-5.5$ for dry waste in the liquid bin. With $\Pl=P(\ell(c)=1\mid\text{evidence})$, the expected utilities are
\begin{align}
U_\text{bin}  &= \Pl - 5.5(1-\Pl), \nonumber\\
U_\text{drum} &= (1-\Pl) - 10\,\Pl, \nonumber\\
U_\text{hand} &= -0.3. \label{eq:util}
\end{align}
The liquid bin beats a hand-over when $\Pl\ge 0.80$; we set the $-5.5$ penalty to put the break-even point there. A risk-neutral agent would use the drum whenever $\Pl\le 0.118$. We use a stricter drum threshold on purpose, $\Pl\le 0.05$, because liquid in the drum breaks the waste rules, and that is worse than a cost in the score. Section~\ref{sec:res-q1} measures what this margin buys.

\section{Method}
\label{sec:method}

\begin{figure*}[t]
\centering
\includegraphics[width=0.78\textwidth]{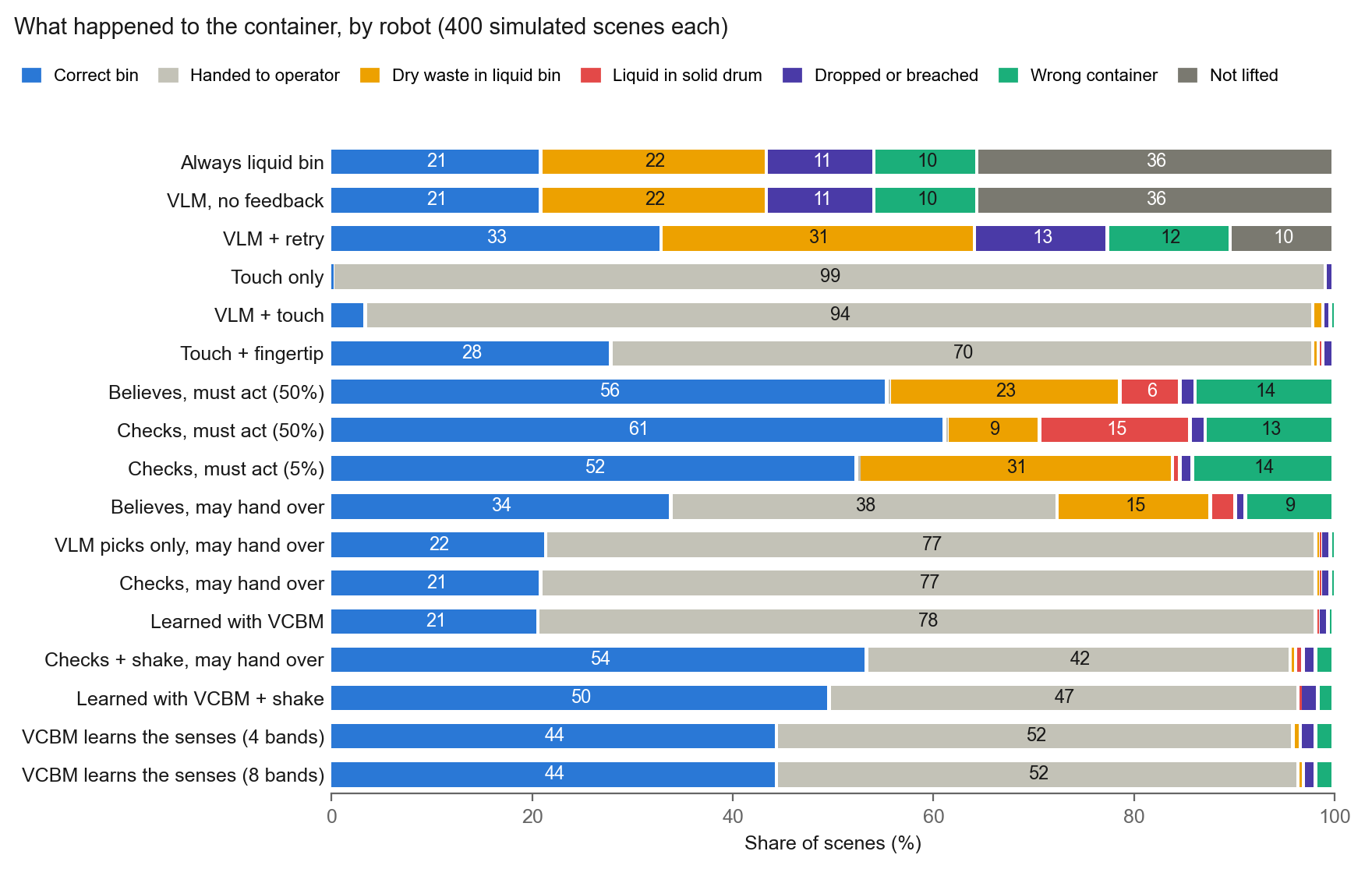}
\caption{Outcomes of all seventeen robots on the same 400 test scenes, including the four robots that can shake the container (Section~\ref{sec:res-shake}).}
\label{fig:outcomes}
\end{figure*}

\subsection{Claim, probe, check, then act or defer}
\label{sec:loop}

\paragraph{Claim.} The VLM gets the instruction and one rendered image of the scene, with the three containers tagged 1 to 3. It answers in JSON: the target's tag, its material, whether it holds liquid (\emph{liquid}, \emph{dry} or \emph{unknown}), a mass estimate and a suggested test. The VLM never sets a force. Grip limits come from measurements and from the site register.

\paragraph{Probe.} The robot closes on the container with 3\,N and reads the fingertip (Section~\ref{sec:fingertip}). It then lifts the container 3\,cm, with a grip computed from the belief (Section~\ref{sec:grasp}), and measures the load. Robots with the shake probe may then shake it (Section~\ref{sec:shake}).

\paragraph{Check.} All evidence updates one belief (Section~\ref{sec:belief}). Two consistency tests catch claims or readings that the model cannot explain. \emph{Weight test:} if the measured mass has a two-sided tail probability below 0.01 under the fragment-free hypotheses consistent with touch, the robot probes again, and hands over if the mismatch persists. \emph{Type test:} the site register states which container type the instruction refers to; if the physical belief gives that type a probability below 0.05, the robot hands over.

\paragraph{Act or defer.}
\begin{equation}
\text{action} =
\begin{cases}
\text{solid drum} & \Pl \le 0.05,\\
\text{liquid bin} & \Pl \ge 0.80,\\
\text{hand over} & \text{otherwise.}
\end{cases}
\label{eq:rule}
\end{equation}

\subsection{Particle belief}
\label{sec:belief}

The belief is a set of $N=8{,}000$ weighted hypotheses~\citep{gordon1993particle}. Each hypothesis $h_i$ samples a container type (uniformly) and a contents class (the liquid and the dry classes each with total prior probability 0.5). It also samples a fill fraction $f\sim\mathcal{U}(0,1)$ (zero for \emph{empty}) and, with probability 0.05, a hidden fragment of $\mathcal{U}(0,0.6)$\,kg. Its mass is
\begin{equation}
\begin{split}
m_i = {}&\max\!\big(\tau_k + 1.5\,\delta_k\,z_i,\ 0.02\big)\\
&+ \rho_c\,(1+0.08\,z'_i)\,V f_i + m_{\text{frag},i},
\end{split}
\end{equation}
with register tare $\tau_k$, tare tolerance $\delta_k$, handbook density $\rho_c$, volume $V=0.6$\,L and $z_i,z'_i\sim\mathcal{N}(0,1)$. Each hypothesis also carries nuisance parameters for the fingertip: an air-gap scale $\mathcal{U}(0.5,2)$, a gain $\mathcal{U}(0.7,1.1)$, an offset $\mathcal{N}(0,8)$\,fF and a permittivity scale $\mathcal{U}(0.7,1.3)$. We made these ranges wider than a datasheet would give.

Evidence $e$ updates the log-weights additively, $\log w_i \leftarrow \log w_i + \log p(e\mid h_i)$. We keep \emph{two} weight vectors: one with all evidence, and a physical one that excludes the VLM. Grip limits, the metal test, the weight test and the type test read only the physical belief. A VLM that is confident and wrong can therefore never raise a grip force or overrule a measurement.

\paragraph{VLM likelihood.} On separate development scenes we count how often the VLM names each material for each true type, and each contents label for true liquid and dry containers. Laplace smoothing turns the counts into a confusion matrix $p(\text{claim}\mid\text{truth})$, which we use as the likelihood. So a VLM that is rarely right about glass hardly moves the belief about glass.

\paragraph{Weight likelihood.} $p(\tilde m\mid h_i)=\mathcal{N}(\tilde m; m_i, 0.03^2)$, with $\tilde m$ in kg.

\subsection{Contents-sensing fingertip}
\label{sec:fingertip}

\paragraph{Sensor.} Each 4\,cm fingertip carries five electrodes, each 8\,mm tall and 20\,mm wide, stacked vertically, together with a coil. Opposing electrodes on the two fingertips form a capacitor across the container, whose dielectric layers (air gap, wall, contents, wall, air gap) are in series~\citep{baxter1997capacitive}:
\begin{equation}
C^* = \frac{\varepsilon_0 A}{2g + 2t/\varepsilon_w + D/\varepsilon_c^*},\qquad
\varepsilon_c^* = \varepsilon_r - \frac{j\sigma}{\omega\varepsilon_0}.
\label{eq:cap}
\end{equation}
Here $A$ is the electrode area, $g$ the air gap, $t$ and $\varepsilon_w$ the wall thickness and permittivity, $D$ the inner diameter, and $\varepsilon_c^*$ the complex permittivity of the contents at angular frequency $\omega$. Readings are taken at 100\,kHz, 1\,MHz and 10\,MHz. A flat pad on a curved wall leaves a mean gap $g_0=(w/2)^2/(6R)$ for pad width $w$ and container radius $R$.

Because $\varepsilon_c^*$ is complex, a conductive liquid such as sludge acts like a conductor at low frequency, and the measured loss does not simply rise with conductivity. This is interfacial (Maxwell--Wagner) relaxation~\citep{kremer2003dielectric}. A metal wall blocks the field, so $C^*$ falls to the gap capacitance and says nothing about the contents. The coil spots this case from the wall's conductivity.

\paragraph{Probing schedule.} Residues sit at the bottom, so at the first station the pad centre is 2.5\,cm above the bench. Each electrode's predicted reading mixes the full and empty predictions, weighted by the fraction of that electrode below the fill level. The pad moves up in 3.6\,cm steps, to at most 12.8\,cm, but only while the belief gives a probability above 0.1 that the level lies above the pad's top edge. Probing stops at once if the coil gives $P(\text{metal})>0.9$.

\paragraph{Simulator--estimator mismatch.} The simulated reading has errors that the estimator is not told about: an extra gap of $\mathcal{U}(0,0.3)$\,mm, a per-grasp gain loss to ground of $\mathcal{U}(-5,25)\%$, an offset of $\mathcal{N}(0,4)$\,fF, 10\% crosstalk between neighbouring electrodes, white noise of 2\,fF, and, on 8\% of containers, a 10--60\,fF film of liquid on the outer wall. The true contents differ from their handbook values by up to $\pm20\%$ in permittivity and by a log-normal factor ($\sigma=0.5$) in conductivity. The estimator uses design and handbook values only (Table~\ref{tab:materials}), with a likelihood standard deviation of $s=\sqrt{8^2+(0.15\,|C|)^2}$\,fF on both the real part and the loss.

\paragraph{Tempering and re-probing.} The 30 values in one reading (five electrodes, three frequencies, two parts) share the same unknown gap, gain and offset, so they are not independent. We divide their joint log-likelihood by $T=4$, a value chosen on development objects. When the robot probes again, it removes the earlier fingertip evidence before adding the new one, because a repeated reading has the same systematic errors.

\begin{table}[t]
\centering
\small
\caption{Handbook parameters used by the estimator. $\rho$: density (kg/L); $\varepsilon_r$: relative permittivity; $\sigma$: conductivity (S/m); $\zeta$: sloshing damping ratio; $t$: wall thickness; $\varepsilon_w$: wall permittivity.}
\label{tab:materials}
\resizebox{\columnwidth}{!}{%
\begin{tabular}{lcccc|lccc}
\toprule
Contents & $\rho$ & $\varepsilon_r$ & $\sigma$ & $\zeta$ & Wall & $t$ (mm) & $\varepsilon_w$ & Grip cap (N)\\
\midrule
Empty   & 0    & 1.0  & 0         & --    & Plastic & 1.5 & 2.3 & 24\\
Wipes   & 0.15 & 1.4  & 0         & --    & Glass   & 3.0 & 6.0 & 17\\
Powder  & 1.10 & 2.6  & 0         & --    & Steel   & 1.0 & metal & 60\\
Oil     & 0.88 & 2.2  & 0         & 0.030 & Lead    & 5.0 & metal & 76\\
Solvent & 0.79 & 24   & $10^{-4}$ & 0.004 & & & &\\
Water   & 1.00 & 78   & 0.01      & 0.005 & & & &\\
Sludge  & 1.30 & 60   & 2.0       & 0.150 & & & &\\
\bottomrule
\end{tabular}}
\end{table}

Table~\ref{tab:materials} already shows the main failure found in Section~\ref{sec:res-q3}: electrically, oil ($\varepsilon_r=2.2$, non-conductive) looks almost the same as powder ($\varepsilon_r=2.6$).

\subsection{Sloshing probe}
\label{sec:shake}

With the container lifted, the wrist makes lateral strokes of $\pm1.5$\,cm, holds still for a window $T_w=1.5$\,s, and measures the mean residual sway force. A free liquid surface keeps swinging in its first antisymmetric mode. Powder, wipes or an empty container settle almost at once. For a liquid of depth $h$ in a cylinder of inner radius $R$, with $\xi=1.841$ the first root of $J_1'$~\citep{abramson1966sloshing,ibrahim2005sloshing},
\begin{gather}
\omega_1^2 = \frac{g\xi}{R}\tanh\frac{\xi h}{R},\\
m_1 = m_\text{liq}\,\frac{2R}{\xi(\xi^2-1)h}\tanh\frac{\xi h}{R}.
\end{gather}
With a nominal shake acceleration $a=3$\,m/s$^2$ and damping ratio $\zeta$, the predicted mean sway is
\begin{equation}
\bar F = m_1 a\,\frac{1-e^{-\zeta' \omega_1 T_w}}{\zeta'\omega_1 T_w}\,\min\!\Big(1,\tfrac{(1-f)H}{0.01\,\text{m}}\Big).
\label{eq:sway}
\end{equation}
Here $\zeta'=\zeta(1+0.01\,\text{m}/h)$ adds the extra damping that the base puts on thin layers, and the last factor removes the response of a container filled to within 1\,cm of its lid ($H$ is the inner height). The wall does not appear in Eq.~\eqref{eq:sway}, so the probe works just as well through metal.

In the simulator, the true damping differs from the handbook value by a log-normal factor ($\sigma=0.5$), the delivered acceleration varies by $\pm20\%$ with grip compliance, the wrist adds 0.015\,N of noise, and a floor of up to 0.02\,N (50\% higher for powder) stands for micro-slip and settling. The estimator uses the handbook $\zeta$, the nominal $a$, a floor of 0.01\,N, and a likelihood standard deviation of $\sqrt{0.02^2+(0.4\bar F)^2}$\,N.

\subsection{Grasping and force limits}
\label{sec:grasp}

The lifting grip is $F=\mathrm{clip}\big(S\,\hat m g/(2\mu_0),\ 3\,\text{N},\ F_\text{cap}\big)$, with safety factor $S=1.43$, assumed friction $\mu_0=0.35$, and $\hat m$ the physical belief's mass estimate. The cap $F_\text{cap}$ is the register's engineered limit for the \emph{weakest} container type that the physical belief still allows with probability above 0.05 (Table~\ref{tab:materials}). Before any probe this is the glass limit of 17\,N, so the robot cannot lift anything heavier than about 0.85\,kg. If the container slips by more than 2\,mm during the lift, the robot lowers it, re-estimates friction from the measured load as $\hat\mu=\mathrm{clip}(0.95\,L/(2F),\,0.2,\,\mu)$, and regrasps with $1.5F$, up to $F_\text{cap}$. If even $F_\text{cap}$ slips, it hands over. During transport, each further 2\,mm of slip raises the grip by 30\%, up to $F_\text{cap}$, and a slip of 3\,cm counts as a drop. A container is breached if either pad presses on it above its true crush limit for more than 40\,ms. One container in twenty is cracked or corroded, which halves its crush limit.

\subsection{Learning the decision with VCBM}
\label{sec:vcbm}

The rule in Eq.~\eqref{eq:rule} is written by hand. Can the same behaviour be learned from a score that only comes at the end of each episode?

\paragraph{Training task.} Each episode is a short decision process. The arm travels for 8 steps, during which actions have no effect. The robot then decides for at most 5 steps (probe, weigh, liquid bin, drum or hand over, plus shake in the sloshing variant), and finally carries the container until step 24. The evidence comes from the same scene sampler, fingertip model and belief as the physics robots, computed ahead of time for each container. The weight is the true mass plus 20\,g of noise. Grasping is not simulated.

The state contains the VLM's contents and material claims; flags for which tests have been done; the band of $\Pl$ (edges at 0.05, 0.2, 0.5 and 0.8); a metal flag; an unexplained-weight flag; the placement; a clock; and two distractors that change on their own. One distractor is a lamp that flickers with probability 0.10 per step and has no effect; the other is a background dose that increments with probability 0.05 and carries a small cost. The score is that of Section~\ref{sec:problem}, minus 0.02 per test and 0.05 per refused request. Training uses 4,000 new containers, with VLM answers resampled from the VLM's real answers on the development scenes.

\paragraph{Fixed safety checks.} As in the rule, the drum is refused when $\Pl>0.05$, and a probed container whose weight the belief cannot explain is handed over. These checks act as a shield~\citep{alshiekh2018shielding}. Without the drum limit, the learner settled on about a 10\% risk of liquid in the drum, because that gave the best expected score. Without the weight check, it sorted containers with hidden fragments.

\paragraph{Causal-role discovery.} For each state variable $i$ and action $a$, VCBM keeps the empirical change rate $\rho_{i,a}=n_{i,a}^{\text{changed}}/n_a$~\citep{selvakumar2026vcbm}. A variable that never changes is \emph{static}; one that changes at a rate above 0.9 under every action is a \emph{clock}. Otherwise VCBM computes, for every pair of actions $a,b$, the two-proportion $z$ statistic comparing $\rho_{i,a}$ with $\rho_{i,b}$. A variable whose largest pairwise $|z|$ exceeds 4 is \emph{controlled}, and the rest are \emph{exogenous}. Roles are first assigned after 2,000 transitions and are re-estimated every 500.

\paragraph{Bookmarks and credit.} A context, made of the controlled and clock variables, becomes a \emph{bookmark} once some action taken in it has changed a controlled variable. Only bookmarked steps get credit. Their values are keyed on the static, controlled and clock variables, so the outside lamp and dose drop out of the table. The original VCBM gives every bookmark the final score, which suits its single choice between two actions. Here several decisions follow one another, so we back up a chain: the last step is credited with the score, and each earlier step with the best running mean at the step after it, as in a Monte Carlo control backup~\citep{sutton2018rl}. Running means and standard errors are kept with Welford's algorithm.

\paragraph{Exploration.} Each action is first tried 10 times per key. After that, $\epsilon$-greedy exploration starts at 0.2 and decays by a factor of 0.995 per episode to a floor of 0.005. Once the two best actions at a key differ by more than 2 standard errors, with at least 18 visits each, exploration at that key drops to the floor. A greedy policy hands over wherever no action has at least 5 visits. The baseline, \emph{uniform credit}, uses the same estimator and exploration, but credits every step and keys on the full state.

\paragraph{Learning the senses.} In the hardest variant, the learner does not see $\Pl$. It sees four raw readings, each cut into 4 or 8 bands at quantiles of 3,000 unlabelled training readings: the coil value, the mean capacitance at 100\,kHz from the first pad position, the weight, and the sway after a shake. It has to learn what each band means from the final score alone. The safety checks still use the physics model.

\section{Experimental Setup}
\label{sec:setup}

\paragraph{Simulation.} Scenes run in MuJoCo~\citep{todorov2012mujoco} with a Cartesian gripper and two force-controlled 4\,cm fingertips, each limited to 80\,N. A box stands in for the cylinder at the contact, because cylinder contact was numerically unstable. Liquid is treated as a fixed mass.

\paragraph{VLM.} Qwen3-VL-8B~\citep{bai2025qwen3vl}, quantised to 4 bits, runs locally on one rendered image per scene, with a fixed prompt and no fine-tuning. Its 500 answers (test and development scenes) are saved, so every robot sees the same claims.

\paragraph{Scenes.} The 400 test scenes contain 100 each of opaque plastic bottles, clear glass jars, steel canisters and lead pots; 203 hold liquid. A quarter of the liquid cases are residues filling 1--15\% of the container. One container in ten hides a metal fragment of 0.02--0.6\,kg, one in twenty is degraded, and the true tares deviate from the register. We fixed the decision thresholds before making the test scenes. An earlier test set was dropped because we had debugged the robots on it.

\paragraph{Robots.} All robots share the scenes, the motion code and, where they use one, the VLM answers (Tables~\ref{tab:main} and~\ref{tab:shake}). Robots without a VLM are told which container to pick. Robots that \emph{must act} use the drum when $\Pl\le0.5$, except for the strict variant ($\Pl\le0.05$). The unaided VLM robot uses a fixed 12\,N grip. Learned policies are selected by validation score, never by test score.

\paragraph{Statistics.} Proportions carry Wilson 95\% intervals~\citep{wilson1927}. Robots are compared scene by scene with the exact conditional McNemar test~\citep{mcnemar1947}, which is conservative when discordant counts are small~\citep{fagerland2013mcnemar}. Learning curves are compared with the Mann--Whitney $U$ test.

\section{Results}
\label{sec:results}

\begin{table*}[t]
\centering
\small
\caption{Outcomes over the same 400 test scenes per robot (\% of scenes). Unsafe: liquid in the solid drum, or a container dropped, lost or breached. The robots from ``Believes VLM, must act'' down share sensors, VLM claims and motion code.}
\label{tab:main}
\resizebox{\textwidth}{!}{%
\begin{tabular}{lccccccc}
\toprule
Robot & Unsafe [95\% CI] & Liquid in drum & Correct bin & Handed over & Dry in liquid bin & Wrong container & Not lifted\\
\midrule
Always liquid bin & 10.75 [8.1, 14.2] & 0 & 21 & 0 & 22.5 & 10.25 & 35.5\\
VLM, no feedback & 10.75 [8.1, 14.2] & 0 & 21 & 0 & 22.5 & 10.25 & 35.5\\
VLM + retry & 13.25 [10.3, 16.9] & 0 & 33 & 0 & 31.25 & 12.25 & 10.25\\
Touch only & 0.75 [0.3, 2.2] & 0 & 0.25 & 99 & 0 & 0 & 0\\
VLM + touch & 0.75 [0.3, 2.2] & 0 & 3.5 & 94.5 & 1 & 0.25 & 0\\
Touch + fingertip & 1.5 [0.7, 3.2] & 0.5 & 28 & 70 & 0.5 & 0 & 0\\
\midrule
Believes VLM, must act & 7.5 [5.3, 10.5] & 6 & 55.5 & 0.25 & 23 & 13.75 & 0\\
Checks VLM, must act & 16.5 [13.2, 20.4] & 15 & 61.25 & 0.25 & 9.25 & 12.75 & 0\\
Checks VLM, must act, strict drum & 2.0 [1.0, 3.9] & 0.75 & 52.5 & 0.25 & 31.25 & 14 & 0\\
Believes VLM, may hand over & 3.5 [2.1, 5.8] & 2.5 & 34 & 38.5 & 15.25 & 8.75 & 0\\
VLM picks only, may hand over & 1.25 [0.5, 2.9] & 0.25 & 21.5 & 76.75 & 0.25 & 0.25 & 0\\
\textbf{Checks VLM, may hand over} & \textbf{1.25} [0.5, 2.9] & 0.25 & 21 & 77.25 & 0.25 & 0.25 & 0\\
Learned with VCBM & 1.25 [0.5, 2.9] & 0.25 & 20.75 & 77.5 & 0 & 0.5 & 0\\
\bottomrule
\end{tabular}}
\end{table*}

\subsection{Q1: The drum threshold provides the safety; deferral keeps dry waste out of the liquid bin}
\label{sec:res-q1}

Table~\ref{tab:main} and Figure~\ref{fig:outcomes} give the outcomes. Each comparison below changes one component only.

\paragraph{Drum threshold.} A robot that must act and uses the drum at $\Pl\le0.5$ ended unsafely in 16.5\% of scenes, and 27\% of the containers it put in the drum held liquid. Tightening the threshold to $\Pl\le0.05$ reduced this to 2.0\% (58 scenes better, none worse; $p<0.0001$). The price was more dry waste in the liquid bin, 31.25\% against 9.25\%, because every uncertain container now went there. Under Eq.~\eqref{eq:util} this is the trade we wanted: a 5\% threshold accepts many cheap errors to avoid an expensive one.

\paragraph{Deferral.} Allowing a hand-over at the same drum threshold changed unsafe endings from 2.0\% to 1.25\% (3 scenes better, none worse; $p=0.25$). It almost removed dry waste from the liquid bin (31.25\% to 0.25\%). But autonomy fell from 52.5\% to 21\% sorted ($p<0.0001$), because 77.25\% of the containers were handed over.

\paragraph{Checking versus believing.} Among robots that may defer, checking the VLM gave 1.25\% unsafe endings against 3.5\% for believing it (9 scenes better, none worse; $p=0.004$). The believing robot sorted more (34\% against 21\%), but 17\% of its drum placements held liquid, against 2.5\% for the checking robot.

\paragraph{The VLM's description.} A robot that used the VLM only to pick the target, and ignored its description, did just as well (21.5\% against 21\% sorted, the same 5 unsafe scenes; $p=0.75$).

Of the 91 containers the checking robot did not hand over, 84 (92\%) went to the correct bin and 5 (5\%) ended unsafely. The unaided robot's fixed 12\,N grip cannot lift a lead pot. Excluding lead pots, its unsafe rate is 12.0\%, against 1.7\% for the checking robot.

\subsection{Q2: Contents sensing is what lets the robot act}
\label{sec:res-q2}

\begin{figure}[t]
\centering
\includegraphics[width=\columnwidth]{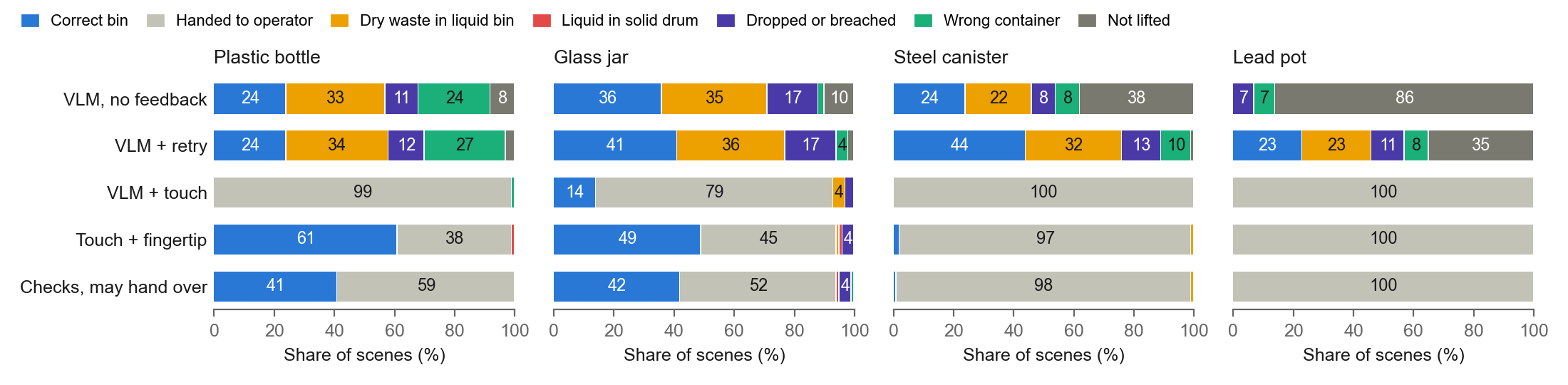}
\caption{Containers sorted correctly without help, by container type, for the main robots. Metal walls block the capacitive fingertip.}
\label{fig:bycat}
\end{figure}

Mass alone cannot tell a bottle of powder from a bottle of water at a similar fill. When forced to decide for every plastic or glass container it weighed, the touch-only robot was right 61\% of the time (121 of 199); with the fingertip it was right 85\% of the time (170 of 200). Under Eq.~\eqref{eq:rule} the touch-only robot hands over almost everything. Adding the fingertip raised correct sorting from 0.25\% to 28\% (112 scenes better, 1 worse), with no detectable change in unsafe endings (0.75\% to 1.5\%; $p=0.25$). The gain is only on non-metal walls (Table~\ref{tab:bytype}, Figure~\ref{fig:bycat}).

\begin{table}[t]
\centering
\small
\caption{Containers sorted correctly without help, by type (\%).}
\label{tab:bytype}
\resizebox{\columnwidth}{!}{%
\begin{tabular}{lccc}
\toprule
Container & VLM + touch & Touch + fingertip & Checks VLM\\
\midrule
Plastic bottle & 0 & 61 & 41\\
Glass jar & 14 & 49 & 42\\
Steel canister & 0 & 2 & 1\\
Lead pot & 0 & 0 & 0\\
\bottomrule
\end{tabular}}
\end{table}

\begin{figure}[t]
\centering
\includegraphics[width=\columnwidth]{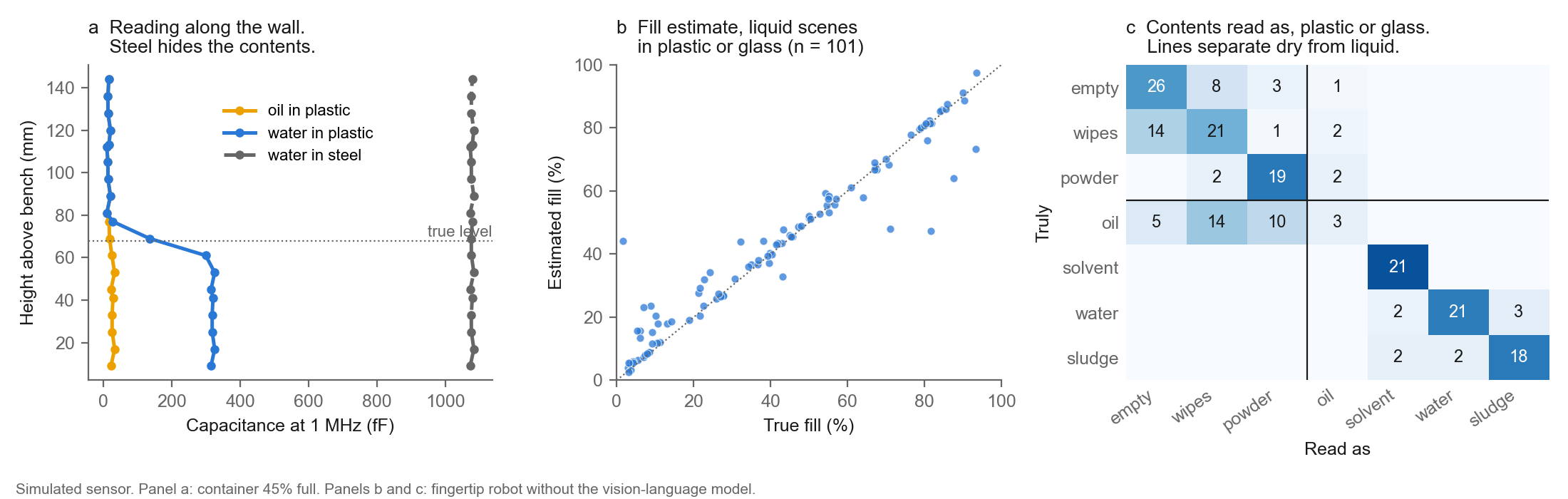}
\caption{Contents-sensing fingertip. (a) Readings along the wall. (b) Estimated against true fill. (c) Confusion between true and estimated contents; oil reads as dry.}
\label{fig:sensing}
\end{figure}

The fingertip separated liquid from dry in 83.0\% of plastic and glass containers (166 of 200). It estimated the fill of liquids to within 3.9\% of the container height on average ($n=101$), and found 18 of 29 small residues (Figure~\ref{fig:sensing}). Oil is the weak point. As Table~\ref{tab:materials} predicts, 29 of 32 oil containers were read as dry.

\begin{figure}[t]
\centering
\includegraphics[width=0.85\columnwidth]{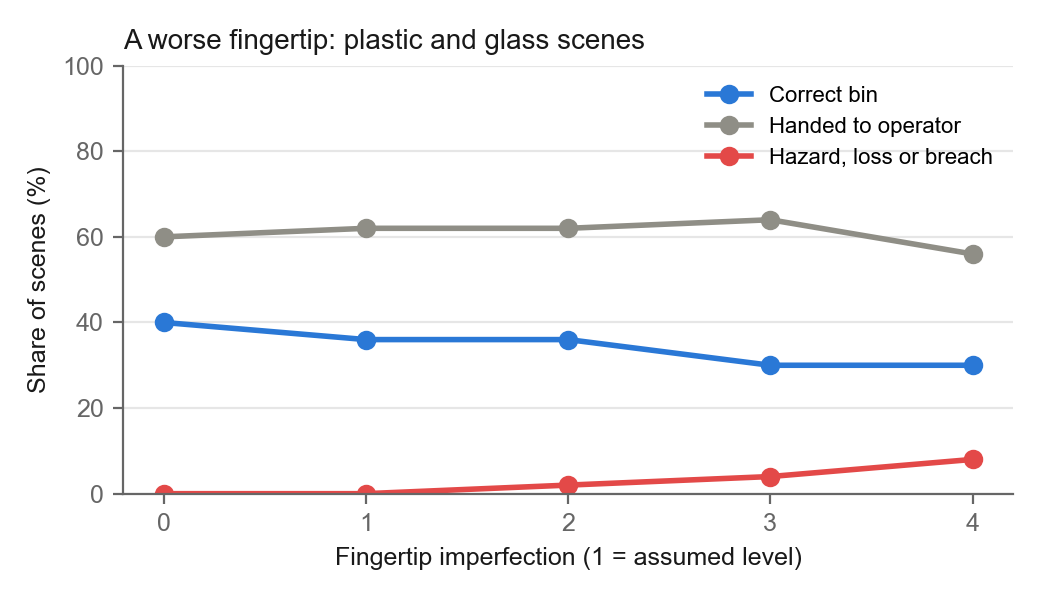}
\caption{Effect of scaling fingertip sensor errors from one to four times the nominal level (50 plastic and glass scenes per level).}
\label{fig:sweep}
\end{figure}

\paragraph{Robustness to sensor error.} With every fingertip nuisance scaled to 1, 2, 3 and 4 times its nominal level (50 plastic and glass scenes per level), correct sorting was 36\%, 36\%, 30\% and 30\%, and the unsafe endings numbered 0, 1, 2 and 4 (Figure~\ref{fig:sweep}). Performance drops slowly. We think the wide nuisance ranges in the belief (Section~\ref{sec:belief}) soak up part of the extra error, but we did not test this on its own.

\subsection{Q3: Where checking fails}
\label{sec:res-q3}

\paragraph{Low-permittivity liquids.} All 8 liquid-in-drum scenes for the touch-checking robots with the 5\% drum threshold held oil.

\paragraph{Metal walls.} Of the checking robot's 309 hand-overs, 188 were steel or lead containers.

\paragraph{Wrong target.} The VLM picked the wrong container in 58 scenes (14.5\%). The type test caught 45 of them, with 3 false alarms in the other 342 scenes; in all, 57 were handed over and 1 was sorted. This only works because the distractors are of a different type. Touch cannot tell two identical bottles apart.

\paragraph{The VLM degraded sorting.} With the fingertip but no VLM, and told the target, the robot sorted 28\%; with the VLM it sorted 21\% (32 scenes worse, 4 better; $p<0.0001$), at a similar unsafe rate (1.5\% and 1.25\%). The VLM named the material correctly for only 7 of 96 glass jars and none of 92 lead pots. For glass jars it judged the contents wrongly in 21 cases and answered \emph{unknown} in 32 of 96. Even after calibration through the confusion matrix, answers like these can pull the posterior away from what was measured. The renders are plain, so a stronger model or real photographs may do better.

\paragraph{The cost of caution.} In 159 of the 309 hand-overs, the most likely decision would have been correct. The weight test found 10 of 11 hidden fragments of 0.2\,kg or more and 1 of 3 smaller ones, with 3 false alarms among 148 fragment-free containers.

\subsection{Learning the decision from a delayed score}
\label{sec:res-vcbm}

\begin{figure}[t]
\centering
\includegraphics[width=\columnwidth]{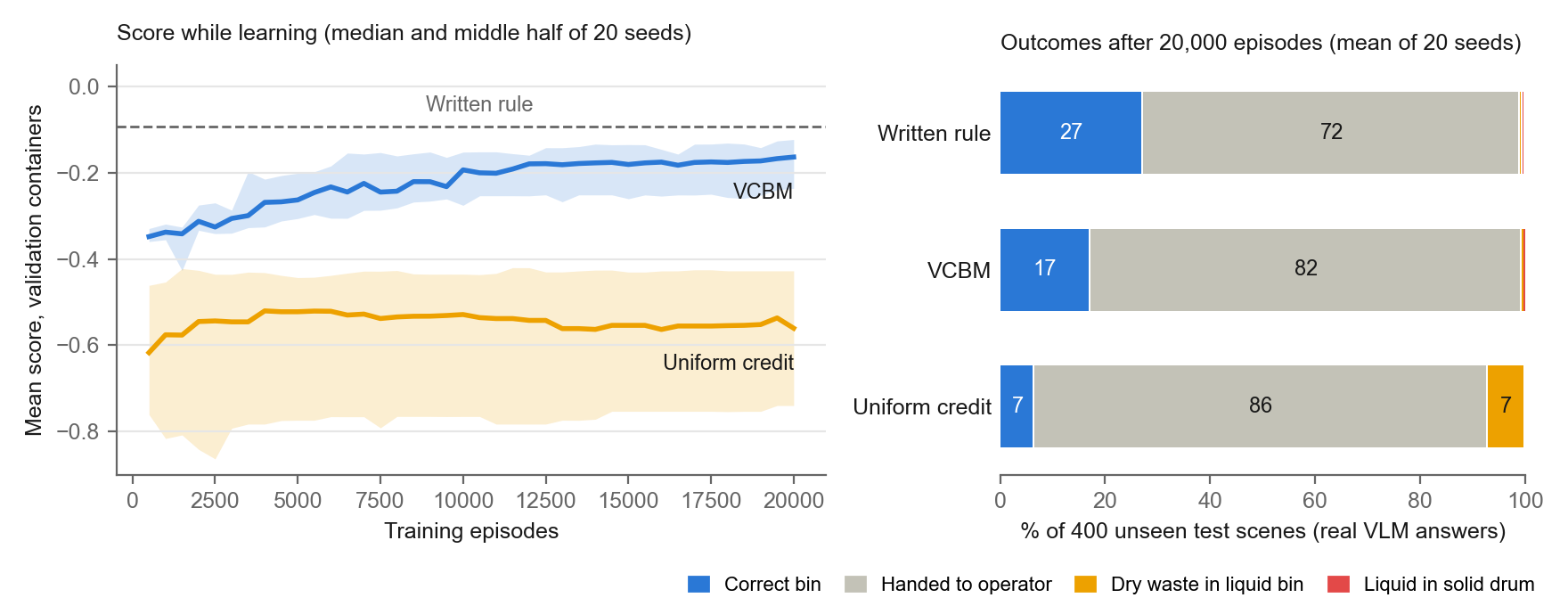}
\caption{Learning from a delayed score. Left: validation score during learning, VCBM against uniform credit. Right: outcomes on the 400 test containers in the training task.}
\label{fig:learning}
\end{figure}

\paragraph{Training task.} Across 20 seeds of 20,000 episodes, VCBM assigned the correct role to all 11 state variables in every seed: the six it controls, the two static VLM claims, the clock, and the two exogenous counters. On the 400 test containers VCBM scored $-0.18$ on average (median $-0.16$), against $-0.64$ for uniform credit (Mann--Whitney $U=0$, $p<10^{-7}$); the written rule scored $-0.09$. Its value table had 327 entries against 12,995 for uniform credit, because dropping the outside counters from the key shrinks the table. VCBM came within 0.1 of the rule in 14 of 20 seeds (median 6,000 episodes); uniform credit never did (Figure~\ref{fig:learning}).

\paragraph{Physics simulation.} The robot \texttt{vcbm} is the full robot with every decision made by the learned policy; grasping, force limits, the type test and transport are unchanged. On the same 400 scenes it sorted 82 containers against 84 for the rule (2 against 0 discordant scenes; $p=0.5$), with the same 5 unsafe scenes, 2 wrong containers against 1, and no dry waste in the liquid bin against 1. It was 1.5\,s faster per scene (15.4\,s against 16.9\,s) because it tests less. It weighed before deciding in only 173 scenes, while the rule always weighs. Both robots handed over every correctly picked container with a fragment of 0.2\,kg or more.

\begin{figure}[t]
\centering
\includegraphics[width=\columnwidth]{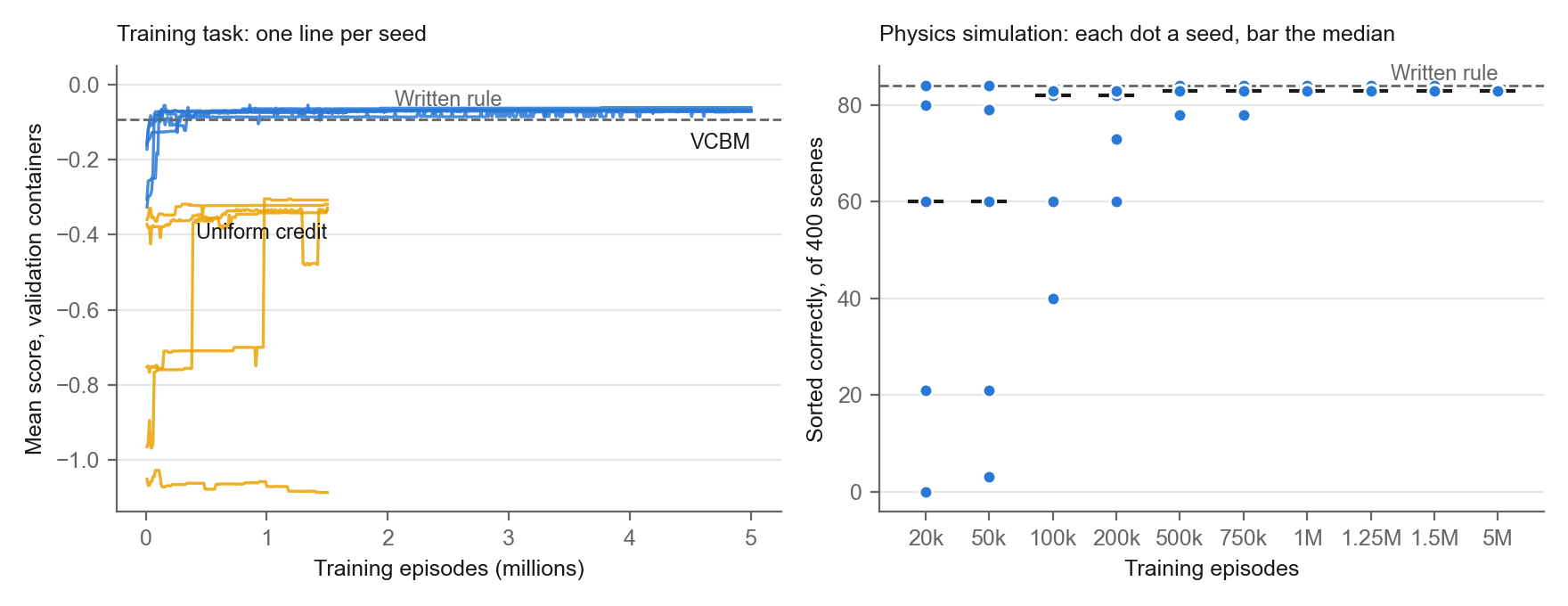}
\caption{Long training. Left: validation score over $5\times10^6$ episodes, one line per seed. Right: containers sorted in the physics simulation by each saved policy.}
\label{fig:long}
\end{figure}

\paragraph{Long training and convergence.} Five further seeds were trained for up to $5\times10^6$ episodes. Seeds that at first handed over almost everything (0 and 21 sorted at 20,000 episodes) reached 83 by $10^6$ episodes. After that, all five sorted 83 or 84, against the rule's 84, with the same 5 unsafe scenes (Figure~\ref{fig:long}). In the training task all five beat the rule from $5\times10^5$ episodes on ($-0.045$ to $-0.089$, against $-0.091$), while uniform credit remained between $-0.32$ and $-1.25$ after $10^6$ episodes. A strict convergence test (no decision change, and no value moving by more than 0.01, within $2.5\times10^5$ episodes) was never passed. But 28 of the 32 remaining decision changes were near-ties between actions of equal value, and each seed's test score moved by less than 0.016 between $1.5\times10^6$ and $5\times10^6$ episodes. Five further seeds trained from scratch converged to the same physics behaviour: 83 or 84 sorted, 5 unsafe, all fragments handed over, and 15.5\,s per scene.

\paragraph{Transfer faults.} Four faults appeared only when the learned policy ran in the physics simulator. The policy ignored the weight in the type test, sorted containers with hidden fragments, tried to lift lead pots before probing (beyond the unprobed grip cap), and did not probe again when the weight test failed. We fixed each one in the robot, and the first three in the training task too. So an abstract decision task and a physical run can disagree in ways that only show up when the policy meets the physics.

\subsection{Sloshing, and learning the senses}
\label{sec:res-shake}

\begin{table}[t]
\centering
\small
\caption{Robots that can shake, on the same 400 scenes (counts).}
\label{tab:shake}
\resizebox{\columnwidth}{!}{%
\begin{tabular}{lcccccc}
\toprule
Robot & Sorted & Hand & Unsafe & Liq.\ & Wrong & Time\\
 & & over & & drum & cont. & (s)\\
\midrule
Checks (no shake) & 84 & 309 & 5 & 1 & 1 & 16.9\\
\textbf{Checks + shake} & \textbf{214} & 169 & 8 & 3 & 7 & 19.4\\
VCBM + shake & 199 & 187 & 8 & 1 & 6 & 18.9\\
VCBM senses, 4 bands & 178 & 206 & 6 & 0 & 7 & 18.7\\
VCBM senses, 8 bands & 178 & 208 & 5 & 0 & 7 & 18.3\\
\bottomrule
\end{tabular}}
\end{table}

\begin{table}[t]
\centering
\small
\caption{Sorted correctly, of 100 per container type.}
\label{tab:shake-type}
\resizebox{\columnwidth}{!}{%
\begin{tabular}{lcccc}
\toprule
Robot & Plastic & Glass & Steel & Lead\\
\midrule
Checks (no shake) & 41 & 42 & 1 & 0\\
Checks + shake & 58 & 68 & 46 & 42\\
VCBM + shake & 58 & 68 & 31 & 42\\
VCBM senses, 4 bands & 50 & 63 & 29 & 36\\
VCBM senses, 8 bands & 54 & 60 & 25 & 39\\
\bottomrule
\end{tabular}}
\end{table}

\begin{figure*}[t]
\centering
\includegraphics[width=0.85\textwidth]{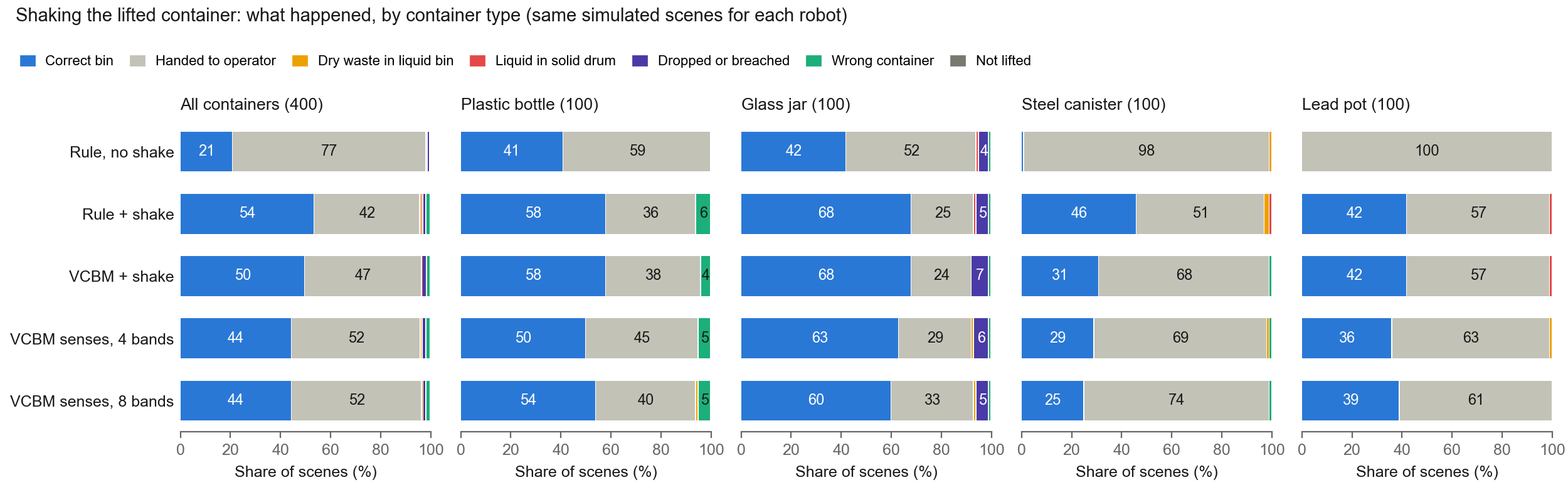}
\caption{The sloshing probe by container type, for the checking robot without the shake and the four robots that can shake.}
\label{fig:slosh}
\end{figure*}

Three robots use the sloshing probe (Tables~\ref{tab:shake} and~\ref{tab:shake-type}, Figure~\ref{fig:slosh}). \emph{Checks + shake} adds one rule: shake once while $0.05<\Pl<0.80$. \emph{VCBM + shake} treats shaking as a sixth action. \emph{VCBM senses} learns from banded raw readings (Section~\ref{sec:vcbm}).

\paragraph{The probe reads through metal.} The checking robot sorted 214 containers with the shake against 84 without it (130 scenes better, none worse; $p<10^{-38}$), including 88 of 200 metal containers against 1. It also sorted more plastic and glass containers, because sloshing settles cases the fingertip leaves open. Oil, for example, sloshes even though it reads as dry. The cost was 2.5\,s more per scene and 3 more unsafe scenes (8 against 5; $p=0.25$). Two of its three liquid-in-drum cases were metal containers with a residue of 4\% or less, which barely slosh. In Eq.~\eqref{eq:sway}, both $m_1$ and the thin-layer damping term work against a small $h$.

\paragraph{VCBM learns when to shake.} With six actions, VCBM sorted 199 containers against 214 for the rule (1 scene better, 16 worse; $p<0.001$), with the same number of unsafe scenes, and was 0.5\,s faster. Nearly all of the gap is on steel (31 against 46). It probed in 368 of 400 scenes, shook in 326 and weighed in only 91. In the training task it scored 0.272 to 0.281 over five seeds, against 0.284 for the rule.

\paragraph{VCBM learns the senses, at a price.} From banded raw readings it sorted 178 of 400 containers with either 4 or 8 bands, against 199 when it reads $\Pl$ (4 bands: 30 scenes against 9, $p=0.001$; 8 bands: 31 against 10, $p=0.0015$). It placed no liquid in the drum, and its unsafe counts did not differ from those of the other shaking robots ($p\ge0.25$). The gap is largest on metal, where sway is the only clue and one band can lump thin residues together with dry contents. In the training task 8 bands learned better than 4 (0.19--0.24 after $4\times10^6$ episodes and still rising, against 0.12--0.15 for 4 bands; rule 0.284). In the physics simulation, though, both sorted 178 (20 discordant scenes each way; $p=1$). Narrow bands are more easily thrown by the gap between the training task's noisy weight and a real lift with grip compliance and slip.

\paragraph{Ceiling.} If the robot is forced to decide on all 400 test containers after every test, the best liquid-bin threshold sorts 376 correctly but puts 18 liquids in the drum. With these sensors, perfect sorting without help is out of reach. Handing over is needed, and it is more than caution.

\section{Discussion}
\label{sec:discussion}

\paragraph{Where the safety comes from.} The ablations put most of the safety down to the decision threshold. The VLM and deferral on their own add much less. Decision theory predicts this. Under Eq.~\eqref{eq:util} the drum looks good whenever the posterior is fairly confident, and an imperfect posterior then lets through a steady trickle of breaches. A threshold below the risk-neutral break-even point (0.05 against 0.118) turns those breaches into hand-overs or into cheap errors in the liquid bin.

\paragraph{What the VLM is for.} With plain renders, the VLM's description added nothing we could measure, and its errors on glass and lead cut autonomous sorting. Its useful job was picking the target, and even that needed a physical type test. Hallucinations~\citep{li2023pope} do less harm when a claim cannot set a force or overrule a measurement, but they still cost autonomy.

\paragraph{Information-gathering actions.} The sloshing probe raised autonomy more than any other part, because it tells the robot most where the capacitive probe is blind. Here the active-perception argument~\citep{bajcsy1988active,bohg2017interactive} comes with numbers attached. A next step is to choose probes by expected information gain in the POMDP~\citep{kaelbling1998pomdp}; VCBM approximates this from the score.

\paragraph{Learning versus writing the rule.} VCBM matched the hand-written policy's outcomes with fewer tests and about 40 times fewer table entries than uniform credit, because finding each variable's role took the outside variables out of the key~\citep{selvakumar2026vcbm,seitzer2021cai}. It did not find a better rule. The score was set to agree with the rule, and the safety checks were fixed. For hardware, where sensor models drift, learning from raw readings is the more useful result, although the safety shield still depends on the physics model.

\section{Limitations}
\label{sec:limits}
\begin{enumerate}\setlength\itemsep{0pt}
  \item \textbf{Simulated sensing.} The estimator uses handbook values but shares the simulator's measurement equations and its list of possible contents, so its accuracy is an upper bound. Fringe fields, temperature and drift are left out, and sloshing follows an analytic model, not a simulated fluid. Domain randomisation~\citep{tobin2017domain} narrows the gap to hardware but does not close it.
  \item \textbf{One VLM, simple images.} One 8B model, one prompt and plain renders. The VLM results hold for this setup, not for VLMs in general.
  \item \textbf{Simplified manipulation.} Straight-line Cartesian motion, one container geometry, liquid as a fixed mass, and a box as the contact proxy.
  \item \textbf{No nuclear conditions.} Gloves, radiation effects on electronics, contamination and pressurised containers are not modelled.
  \item \textbf{Chosen thresholds.} We picked the thresholds and did not optimise them; a site would set them from its safety case.
  \item \textbf{Closed world.} The belief and the learned policies know only seven substances. We have not tested what happens with an unknown substance or a drifting sensor.
  \item \textbf{Model-based shield.} Even the robot that learns the senses relies on the physics model's $\Pl$ to refuse the drum.
\end{enumerate}

\section{Conclusion}
\label{sec:conclusion}

We treated a VLM's description of a container as a claim to test by touch before an action that cannot be undone, and we made handing over to an operator a planned outcome. In 400 simulated glovebox sorting scenes, a strict drum threshold gave most of the safety, and checking the VLM was safer than believing it. The price was autonomy, lost mostly on metal containers. A sloshing probe that works through any wall won much of it back. A causal credit-assignment learner matched the rule from a delayed score with fewer tests, and could learn what raw readings mean. The next steps are a hardware fingertip and wrist sensor on real containers, open-world tests with unseen substances and drifting sensors, probe selection by expected information gain, and a safety shield that does not depend on the physics model.

\end{document}